\documentclass{article}

\usepackage{PRIMEarxiv}

\usepackage[utf8]{inputenc} % allow utf-8 input
\usepackage[T1]{fontenc}    % use 8-bit T1 fonts
\usepackage{hyperref}       % hyperlinks
\usepackage{url}            % simple URL typesetting
\usepackage{booktabs}       % professional-quality tables
\usepackage{amsfonts}       % blackboard math symbols
\usepackage{nicefrac}       % compact symbols for 1/2, etc.
\usepackage{microtype}      % microtypography
\usepackage{lipsum}
\usepackage{amsmath}
\usepackage{multirow}
\usepackage{pifont}
\usepackage{fancyhdr}       % header
\usepackage{graphicx}       % graphics
\usepackage{subfig}
\graphicspath{{media/}}     % organize your images and other figures under media/ folder

\title{Generative Multi-Label Image Classification Using a Fixed-Routing Mixture of Experts
}

\author{
  Heng Tian \\
  Department of Computer Science and Engineering \\
  East China University of Science and Technology \\
  Shanghai, 200237, P.R. China \\
  \texttt{tianheng@mail.ecust.edu.cn}
}

\begin{document}
\maketitle

\begin{abstract}
Multi-Label Image Classification (MLIC) aims to predict multiple semantic labels for a given image. Existing methods typically model label dependencies within a unified parameter space using graph-based or attention-based architectures. However, diverse label co-occurrence patterns exhibit distinct semantic structures and statistical properties, making them difficult to capture within a single shared parameter space. To address this issue, we propose a generative MLIC framework based on Fixed-Routing Mixture-of-Experts (FR-MoE), which explicitly models label co-occurrence through expert specialization. Specifically, we replace Feed-Forward Network layers in the Transformer with multiple independent experts and pre-assign correlated labels to the same expert according to label co-occurrence statistics. Unlike conventional Mixture-of-Experts (MoE) methods relying on learnable dynamic routing, FR-MoE adopts a deterministic routing strategy defined before training, avoiding routing instability and eliminating the need for auxiliary load-balancing losses. This design improves optimization stability while maintaining strong modeling capability. Furthermore, we investigate the influence of expert scale and model capacity in generative MLIC. Results show that increasing expert capacity significantly improves performance on datasets with large label spaces, demonstrating the effectiveness of MoE in modeling complex label co-occurrence patterns. Based on this observation, we design an expert configuration to balance model capacity and computational efficiency. Experiments on four benchmarks, including VOC, COCO, NUS-WIDE, and VG500, demonstrate that FR-MoE achieves competitive performance across all datasets and improves the modeling of complex label dependencies.
\end{abstract}

% keywords can be removed
\keywords{Generative Multi-label image classification \and Mixture-of-experts \and Fixed-routing \and Label co-occurrence}

\section{Introduction}
Multi-Label Image Classification (MLIC) aims to recognize multiple semantic concepts from a predefined label set for a given image~\cite{xrays,human_atrr,reco_pro,rpc_datasets,ZHOU2023109203}. In this task, labels often exhibit significant co-occurrence patterns and dependency relationships. Modeling label co-occurrence has been widely regarded as a key factor for improving MLIC performance. Prior studies~\cite{lc-survey} model label dependencies through various approaches, including graph convolutional networks (GCNs)~\cite{ml-gcn,gkgnet}, recurrent neural networks~\cite{cnn-rnn}, graph attention mechanisms~\cite{gatn}, and self-attention mechanisms~\cite{query2label,ml-decoder}. 

These methods typically model all label relationships within a unified parameter space, implicitly assuming that diverse label co-occurrence patterns can be captured by a single model. However, in real-world scenarios, different label co-occurrences often correspond to multiple semantic substructures with distinct statistical properties and composition patterns. Such diversity makes it difficult for a unified modeling paradigm to simultaneously capture all dependency patterns effectively. From this perspective, label co-occurrence modeling can be viewed as a process of capturing multiple latent patterns, which naturally motivates a divide-and-conquer strategy~\cite{KUMAR201923}. 

Mixture-of-Experts (MoE)~\cite{moe-survey} introduces multiple independent expert networks and selectively assigns inputs to different experts, thereby enabling modeling of diverse pattern distributions. This is particularly beneficial when the number of labels increases, as relationships among labels may become weak or even irrelevant. Therefore, MoE provides advantages in modeling complex combinatorial label structures and helps alleviate the representation bottleneck of unified parameter modeling.

Motivated by this, we propose a generative MLIC method based on Fixed-Routing Mixture-of-Experts (FR-MoE), which explicitly models label co-occurrence by assigning highly correlated labels to the same expert. Specifically, we replace the Feed-Forward Network (FFN) in the Transformer~\cite{transformer} with $E$ independent expert networks, where each expert is implemented as an FFN, thereby breaking the conventional dense parameter-sharing paradigm. 

%Depending on the activation strategy, MoE can be categorized into dense and sparse variants. Dense MoE activates all experts in each forward pass, resulting in substantial computational overhead, while sparse MoE activates only a subset of experts via a routing mechanism, significantly increasing model capacity without noticeably increasing inference cost. As a result, sparse MoE is more widely adopted in practice~\cite{deepseek_r1,moe-survey}. 

Unlike most existing MoE approaches that rely on learnable dynamic routing mechanisms for expert selection~\cite{moe,deep_moe,swith_transformer,moec}, we explicitly determine the expert assignment strategy before training. In FR-MoE, labels with strong semantic correlations are pre-assigned to the same expert. This fixed routing design simplifies the training process and improves optimization stability while preserving model expressiveness. Moreover, dynamic routing-based MoE may assign the same input to different experts across forward passes~\cite{deepseekv32}, introducing additional instability, whereas FR-MoE effectively avoids this issue through deterministic expert assignment.

Scaling laws indicate that increasing model capacity generally leads to improved performance~\cite{scalinglaw,scalinglaw-moe,scalinglaw2}. MoE architectures enable effective scaling of model capacity without significantly increasing inference cost. Based on this observation, we further analyze the impact of model depth and expert scale within the MoE framework in the context of MLIC. Experimental results show that increasing the number of experts significantly improves performance on datasets with a large number of labels, suggesting that larger capacity facilitates modeling complex label co-occurrence patterns. However, as the number of experts continues to grow, performance gains gradually diminish, indicating that capacity scaling alone cannot sustain improvements. Based on this analysis, we avoid blindly increasing model complexity in FR-MoE. Instead, we adopt a carefully designed expert configuration to balance modeling capacity and computational cost, thereby more effectively capturing label co-occurrence patterns.

We evaluate FR-MoE on four widely used MLIC benchmark datasets, including VOC~\cite{voc}, COCO~\cite{coco}, NUS-WIDE~\cite{nus_wide}, and VG500~\cite{vg500}. Experimental results demonstrate that FR-MoE achieves competitive performance across all datasets. The main contributions are summarized as follows:
\begin{itemize}
	\item We propose a label co-occurrence guided MoE framework that explicitly models label dependencies through expert specialization, improving model capacity without significantly increasing inference cost;
	
	\item We design a fixed-routing MoE architecture, FR-MoE, which eliminates the need for auxiliary loss functions, thereby simplifying training and improving optimization stability;
	
	\item Extensive experiments on four benchmark datasets validate the effectiveness of the proposed method, where FR-MoE achieves state-of-the-art performance across all datasets.
\end{itemize}

The remainder of this chapter is organized as follows. In Section \ref{sec5:method}, we present the proposed FR-MoE in detail, including the overall architecture, MoE layer design, fixed routing strategy, spectral clustering-based label--expert assignment, and loss function. Section \ref{sec5:experiments} describes the experimental setup and results, including datasets, implementation details, hyperparameter studies, and comparisons with existing methods. Section \ref{sec5:ablition} provides ablation studies to analyze the effects of shared experts, expert merging strategies, and label correlation modeling. Finally, Section \ref{sec5:conclution} concludes this chapter and discusses future research directions.

\section{Related Work}

\subsection{Multi-label Image Classification}
Existing neural-network-based multi-label image classifiers can generally be categorized into discriminative and generative approaches. Discriminative models~\cite{ml-decoder,ml-gcn,query2label,gkgnet} assign an independent classifier to each category. During inference, a unified decision threshold is applied to the output logits of all classifiers: a label is predicted as present if its corresponding logit exceeds the threshold; otherwise, it is considered absent. In the natural language processing (NLP) domain, generative models~\cite{gpt,gpt-2,gpt-3,gpt-4} have increasingly outperformed discriminative models~\cite{bert,roberta}, largely owing to their strong scalability. Inspired by this success, recent works~\cite{ntp,mltr} have begun to explore the application of generative approaches to MLIC for future works. Generative approaches formulate multi-label recognition as a label generation problem conditioned on the input image, analogous to treating image-to-label prediction as a translation process in machine translation. Under this formulation, explicit decision thresholds are no longer required. Moreover, when modeling label co-occurrence, generative models do not need to process all labels simultaneously, which reduces training overhead and improves scalability.
In this work, we adopt a generative framework.

\subsection{Label Co-occurrence}
Prior work has provided empirical evidence that explicitly modeling label co-occurrence leads to improved performance. Discriminative methods model global label co-occurrence over the full label space, whereas generative methods model local co-occurrence among labels present in an image. GATN~\cite{gatn} and Query2Label~\cite{query2label} leverage self-attention to capture rich and effective label correlations. ML-GCN~\cite{ml-gcn} models label co-occurrence by constructing a label graph and propagating label correlations via graph convolution. GKGNet~\cite{gkgnet} models label co-occurrence via dynamic graph convolution over a unified label–image graph. Zhang et al.~\cite{ZHANG2026111959} propose a dynamic multi-modal hypergraph framework that integrates visual features, label co-occurrence statistics, and textual embeddings to model high-order label dependencies for semi-supervised multi-label image recognition. CNN-RNN~\cite{cnn-rnn} and MLTR~\cite{mltr} model semantic label dependencies by learning joint image–label embeddings using RNNs and attention mechanisms, respectively. In contrast to these methods that explicitly encode label correlations in a shared representation space, our approach leverages a MoE architecture to implicitly capture label co-occurrence by decomposing the label space into specialized experts, enabling more targeted and scalable modeling of label dependencies.

\subsection{Mixture-of-Experts (MOE)}
As model scale continues to increase, the growth in parameter size leads to significant computational and storage overhead. To address this issue, MoE has been proposed as a conditional computation paradigm that increases model capacity while controlling inference cost. This idea was first introduced by Jacobs \textit{et al.}~\cite{a-moe}, where a gating network was employed to combine multiple expert models through weighted aggregation, enabling dynamic expert selection according to input samples. Bahrololoum and Nezamabadi-pour~\cite{BAHROLOLOUM2017169} develop a multi-expert image annotation framework that fuses labels obtained from prototypes in feature and concept spaces, whereas our method incorporates label-co-occurrence-guided fixed routing into a generative Transformer decoder.

In traditional MoE architectures, soft gating mechanisms are commonly adopted to fuse outputs from all experts. However, such mechanisms require computing outputs of every expert, resulting in computational complexity that increases linearly with the number of experts, thereby limiting scalability for large-scale models. With development of large deep learning models, sparse MoE architectures have been proposed. By introducing sparse routing strategies, only a small subset of experts is activated for each input, allowing parameter scale to increase significantly while maintaining nearly constant computational cost. Representative approaches usually employ Top-$k$ routing mechanisms, where experts with highest gating scores are selected for computation, substantially improving model scalability.

In recent years, sparse MoE has been widely integrated into Transformer architectures, typically replacing Feed-Forward Network (FFN) layers to significantly increase model capacity without substantially increasing computation cost. For example, GShard~\cite{gshard} and Switch Transformers~\cite{swith_transformer} scale model size to trillion-parameter levels through sparse expert mechanisms and achieve remarkable performance improvements in machine translation and language modeling tasks. Subsequently, MoE architectures have also been extensively applied to large language models and multimodal models. Representative examples include Mixtral~\cite{mixtral} and DeepSeek-V3~\cite{deepseek-v3}, both of which adopt sparse expert structures to improve model capacity and computational efficiency.

However, sparse routing mechanisms often suffer from expert load imbalance during training, where a small number of experts are frequently activated while others remain underutilized for long periods, reducing overall model utilization efficiency. To alleviate this issue, existing methods commonly introduce auxiliary losses to regularize expert usage distributions, encouraging more balanced training among experts. Nevertheless, these approaches increase complexity of optimization objectives and are often sensitive to hyperparameter settings. Some studies further explore non-learnable expert assignment strategies, such as Hash Layer~\cite{hash_layer}, which maps inputs to predefined experts through hash functions to avoid load imbalance. However, this strategy weakens model capability to adaptively select experts according to semantic information. In contrast, our FR-MoE adopts a predefined yet semantically informed routing strategy based on label co-occurrence, which inherently ensures balanced expert utilization while preserving the model's ability to capture meaningful label dependencies without introducing additional optimization complexity.

\section{Preliminary}

MLIC aims to recognize multiple semantic labels for a given image from a predefined label set. To provide a unified formulation of this task, we describe it from three perspectives: label space, input space, and output space.

We define target label vocabulary as
\begin{equation}
	\mathcal{V} = \{ y_1, y_2, \dots, y_C \},
\end{equation}
where \( C \) denotes total number of categories. Different from mutual exclusiveness assumption in single-label classification, labels in MLIC usually exhibit co-occurrence relationships and semantic dependency structures.

We define image input space as
\begin{equation}
	\mathcal{X} \subset \mathbb{R}^{H \times W \times 3},
\end{equation}
where \( H \) and \( W \) denote image height and width, respectively, and 3 represents RGB channels.

We define output of MLIC as a subset over label space, and corresponding output space is formulated as
\begin{equation}
	\mathcal{Y} \subseteq \mathcal{V}.
\end{equation}
For an arbitrary image \( \mathbf{x} \in \mathcal{X} \), corresponding labels are represented as
\begin{equation}
	\mathbf{y} = \{ y_1, y_2, \dots, y_N \}, \mathbf{y} \in \mathcal{V},
\end{equation}
where \( N \) denotes number of labels contained in image and satisfies \( 1 \leq N \leq C \).

\section{Method} \label{sec5:method}

We aim to model label co-occurrence in MLIC using a sparse Mixture-of-Experts (MoE) framework with a predefined expert assignment strategy. Under a generative encoder--decoder paradigm, we introduce a Fixed-Routing MoE (FR-MoE) mechanism. By constructing a label-to-expert mapping via spectral clustering, we explicitly model label dependencies while improving model expressiveness, maintaining computational efficiency, and enhancing training stability.

\subsection{Overall Architecture}

\begin{figure*}[t]
	\centering
	\includegraphics[width=1.0\linewidth]{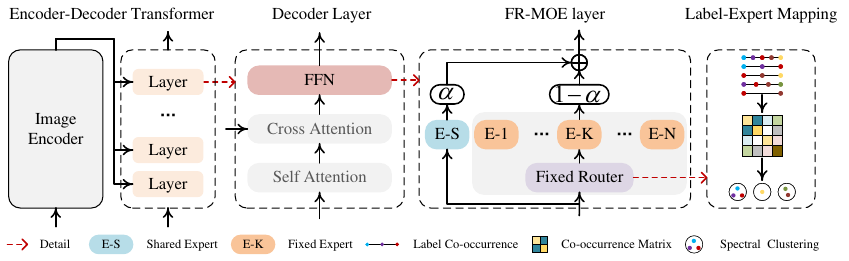}
	\caption{Overview of the FR-MoE architecture. Given an input image, encoder first extracts visual features and passes them to the decoder. Fixed-routing Mixture-of-Experts module in decoder assigns experts based on label co-occurrence patterns. Specifically, label co-occurrence matrix is first computed from training data, and spectral clustering is then applied to partition labels into several groups, thereby establishing mapping from labels to experts. Fixed router assigns different labels to corresponding experts according to this mapping, enabling explicit modeling of label dependency relationships}
	\label{fig:chap_5:main}
\end{figure*}

As illustrated in Fig.~\ref{fig:chap_5:main}, we adopt the generative encoder--decoder framework. We do not employ the widely used decoder-only architecture in language models~\cite{gpt-2,gpt-3} and some multimodal models~\cite{gpt}, due to three main considerations.

First, language models are inherently unimodal and do not involve cross-modal feature fusion, whereas generative MLIC requires explicit integration of visual and label modalities. Second, decoder-only architectures are typically used to leverage large-scale pretrained language models, which are not required for MLIC. Third, the encoder--decoder architecture effectively utilizes deep visual representations from pretrained image encoders while significantly reducing training and memory costs. In contrast, adopting a decoder-only architecture with intermediate visual features (e.g., from Swin Transformer~\cite{swin_transformer}) would substantially increase decoder width, leading to higher computational complexity and memory consumption. Moreover, directly using global representations from classification heads designed for single-label tasks (e.g., Vision Transformer (ViT)~\cite{vit}) is suboptimal, as such representations lack fine-grained semantic modeling and fail to capture label co-occurrence relationships.

Different from MLTR~\cite{mltr}, we entirely remove convolutional neural networks~\cite{resnet} and build the encoder solely based on Transformer architectures~\cite{transformer,swin_transformer}. In the decoder, we replace the standard FFN with the proposed FR-MoE module. The overall encoder--decoder Transformer structure is described in \cite{transformer}. In the remainder of this section, we focus on the FR-MoE layer.

\subsection{MoE Layer}

In the original Transformer, the hidden representation from the attention module at layer $l$,
\(
\mathbf{h}_{\mathrm{a}}^l \in \mathbb{R}^{N \times D}
\),
is fed into a Feed-Forward Network (FFN) consisting of two MLP layers:
\begin{equation}
	\mathbf{h}_{\mathrm{FFN}}^l = \mathrm{FFN}(\mathbf{h}_{\mathrm{a}}^l), \quad 
	\mathbf{h}_{\mathrm{FFN}}^{l} \in \mathbb{R}^{N \times D},
\end{equation}
where $N$ denotes the label sequence length and $D$ is the hidden dimension. Residual connections~\cite{resnet} and layer normalization~\cite{ln} are omitted for simplicity.

\subsection{FR-MoE Layer}

As shown in Fig.~\ref{fig:chap_5:main}, we replace the standard FFN with the proposed FR-MoE layer, which consists of two complementary types of experts: shared experts and specialized experts. Shared experts capture label-agnostic representations, while specialized experts focus on modeling label-dependent structures, particularly label co-occurrence.

Unlike early MoE designs where each expert is a standard FFN, we adopt the SwiGLU~\cite{swiglu} structure to enhance representation capacity. For an input
\(
\mathbf{x} \in \mathbb{R}^{N \times D}
\),
the SwiGLU-based FFN is defined as:
\begin{equation}
	\mathrm{FFN}_{\mathrm{SwiGLU}}(\mathbf{x})
	= \big(\mathbf{x}\mathbf{W}_a \odot \mathrm{SiLU}(\mathbf{x}\mathbf{W}_b)\big)\mathbf{W}_2,
\end{equation}
where
\(
\mathbf{W}_a, \mathbf{W}_b \in \mathbb{R}^{D \times D_{\mathrm{ff}}}
\),
\(
\mathbf{W}_2 \in \mathbb{R}^{D_{\mathrm{ff}} \times D}
\),
$\odot$ denotes element-wise multiplication, and $\mathrm{SiLU}(z)=z\cdot\sigma(z)$.

The outputs of shared and specialized experts are adaptively fused:
\begin{equation}
	\mathbf{h}_{\mathrm{FR\text{-}MoE}}^l
	= \alpha \mathbf{h}_{\mathrm{share}}^l
	+ (1-\alpha)\mathbf{h}_{\mathrm{spec}}^l.
\end{equation}
This convex combination stabilizes optimization, maintains feature scale consistency, and balances generalization and dependency modeling.

\subsection{Shared Experts}
Shared experts apply a label-agnostic transformation to all inputs, capturing global visual representations shared across categories and providing a stable and generalizable feature foundation.

\subsection{Specialized Experts}
Specialized experts aim to increase model capacity under controlled computational cost. We adopt a fixed routing strategy, where label-to-expert assignments are determined before training and remain unchanged during training and inference. This ensures consistent expert activation, reduces routing overhead, and improves optimization stability.

\subsection{Fixed Routing}
Most existing MoE methods rely on learnable dynamic routing, which often requires auxiliary losses~\cite{swith_transformer,erc} or clustering objectives~\cite{moec} to maintain load balancing, and may drop tokens during training, harming stability and efficiency.

In contrast, we adopt a predefined fixed routing strategy that avoids additional parameters and auxiliary losses. Let the label set be
\(
\mathcal{Y}=\{1,\dots,C\}
\).
We construct a label co-occurrence matrix
\(
\mathbf{A}\in\mathbb{R}^{C\times C}
\),
where $\mathbf{A}_{ij}$ denotes the co-occurrence frequency of labels $i$ and $j$. Given $K$ experts, spectral clustering partitions labels into $K$ disjoint subsets
\(
\{\mathcal{Y}_k\}_{k=1}^K
\),
yielding a deterministic mapping
\(
\mathcal{M}:\mathcal{Y}\rightarrow\{1,\dots,K\}.
\)
During training and inference, labels are routed according to $\mathcal{M}$ without additional routing parameters.

\subsubsection{Spectral Clustering for Fixed Routing}

To model label co-occurrence and guide expert assignment, we construct a graph from the co-occurrence matrix and perform spectral clustering.

\subsubsection{Graph Construction}
We treat $\mathbf{A}$ as the adjacency matrix of an undirected weighted graph. The degree matrix
\(
\mathbf{D}\in\mathbb{R}^{C\times C}
\)
is defined as:
\begin{equation}
	\mathbf{D}_{ii} = \sum_{j=1}^{C} \mathbf{A}_{ij}.
\end{equation}

\subsubsection{Normalized Graph Laplacian}
We use the symmetric normalized Laplacian:
\begin{equation}
	\mathbf{L}
	= \mathbf{I}
	- \mathbf{D}^{-\frac{1}{2}}
	\mathbf{A}
	\mathbf{D}^{-\frac{1}{2}}.
\end{equation}

\subsubsection{Spectral Embedding}
We compute the $K$ eigenvectors corresponding to the smallest eigenvalues of $\mathbf{L}$ and form
\(
\mathbf{U}\in\mathbb{R}^{C\times K}
\).
Each row $\mathbf{u}_i$ represents label $i$ in the spectral space.

\subsubsection{Clustering and Mapping}
We apply $K$-means on rows of $\mathbf{U}$ to partition labels into
\(
\{\mathcal{Y}_k\}_{k=1}^{K}
\),
yielding the mapping:
\begin{equation}
	\mathcal{M}:\mathcal{Y}\rightarrow\{1,\dots,K\}.
\end{equation}
This mapping is computed once before training and remains fixed.

\subsection{Training: Teacher Forcing}

During training, the Teacher Forcing strategy~\cite{teacher-forcing} is typically adopted, where the ground-truth historical sequence \( y_{<t} \) is fed into the model as input. Specifically, the target sequence is shifted to the right by one position to form the input:
\begin{equation}
	\text{Input} = (\texttt{<SOS>}, y_1, \dots, y_{m-1}),
\end{equation}
and the corresponding prediction targets are obtained by shifting the sequence to the left by one position:
\begin{equation}
	\text{Target} = (y_1, y_2, \dots, y_m, \texttt{<EOS>}).
\end{equation}
Here, \( \texttt{<SOS>} \) and \( \texttt{<EOS>} \) denote the start-of-sequence and end-of-sequence tokens, respectively.

%The training objective is to maximize the log-likelihood:
%\begin{equation}
%	\mathcal{L}_{\text{MLE}}
%	=
%	-
%	\sum_{t=1}^{m}
%	\log
%	P(y_t \mid y_{<t}, \mathbf{x}),
%\end{equation}
%which is equivalent to minimizing the cross-entropy loss. Due to the masking mechanism, all time steps can be computed in parallel.

Unlike discriminative models that are commonly optimized using the Binary Cross-Entropy (BCE) loss, we adopt a standard NLP training objective and optimize the model by maximizing the following likelihood function:
\begin{equation}
	\mathcal{L}= \sum_{j=1}^{E - 1} \log P(y_j \mid y_0, y_1, \dots, y_{j-1}; x, \theta),
	\label{eq:loss}
\end{equation}
where $y_0$ denotes the start token \texttt{"<SOS>"}, and the conditional probability $P(\cdot)$ is modeled by MLTR parameterized by $\theta$. 

In practice, we employ the cross-entropy loss function:
\begin{equation}
	\mathcal{L}_{ce} = -\frac{1}{E - 1}\sum_{t=1}^{E - 1} \sum_{v=1}^{|\mathcal{V}|} y_{t, v} \log \left(\hat{y}_{t, v}\right),
	\label{ce}
\end{equation}
where \( y_{t,v} \) denotes the one-hot representation of the target token at position \( t \), \( \hat{y}_{t,v} \) is the predicted probability for token \( v \) at position \( t \), and \( E \) denotes the length of the target sequence. Due to the masking mechanism, all time steps can be computed in parallel.

\subsection{Inference}

During inference, an autoregressive generation strategy is adopted. Given the start-of-sequence token \( \texttt{<SOS>} \), the model recursively performs:
\begin{equation}
	\hat{y}_t
	=
	\arg\max_{y}
	P(y \mid \hat{y}_{<t}, \mathbf{x}),
\end{equation}
until the end-of-sequence token is generated or a predefined maximum length is reached.

\section{Experiments and Discussion} \label{sec5:experiments}

\subsection{Datasets}
We evaluate the proposed FR-MoE on four widely used MLIC benchmarks: PASCAL VOC 2007 (VOC) ~\cite{voc}, Microsoft COCO (COCO) ~\cite{coco}, NUS-WIDE ~\cite{nus_wide}, and Visual Genome 500 (VG500) ~\cite{vg500}.The VOC dataset consists of natural scene images annotated with 20 object categories and has long served as a standard benchmark for MLIC. The COCO dataset provides images with more complex scenes, multiple object instances, and richer scale variations compared with VOC. NUS-WIDE contains real-world images collected from Flickr, offering 81 commonly used semantic concept labels for evaluation. The VG500 dataset, constructed by selecting the 500 most frequent object categories from Visual Genome~\cite{vg}, features a larger category scale and finer-grained semantic annotations. Collectively, these datasets differ substantially in dataset scale, number of categories, semantic granularity, and scene complexity, thereby providing a diverse set of evaluation benchmarks for MLIC.

\begin{table}[!ht]
	\centering
	\caption{Dataset statistics.}
	\resizebox{1\textwidth}{!}{
	\begin{tabular}{cccccc}
		\toprule
		         Dataset          & Number of categories &  Set  & Maximum label number & The total number of labels & Number of images \\ \midrule
		  \multirow{2}{*}{VOC}    & \multirow{2}{*}{20}  & Train &          6           &            7306            &       5011       \\
		                          &                      & Test  &          5           &            7013            &       4952       \\ \midrule
		  \multirow{2}{*}{COCO}   & \multirow{2}{*}{80}  & Train &          18          &           241035           &      82783       \\
		                          &                      & Test  &          15          &           116592           &      40504       \\ \midrule
		\multirow{2}{*}{NUS-WIDE} & \multirow{2}{*}{81}  & Train &          11          &           289460           &      119103      \\
		                          &                      & Test  &          13          &           123567           &      50720       \\ \midrule
		 \multirow{2}{*}{VG500}   & \multirow{2}{*}{500} & Train &          41          &          1128324           &      82904       \\
		                          &                      & Test  &          36          &           136092           &      10000       \\ \bottomrule
	\end{tabular}
}
	\label{tab:chap2:dataset}
\end{table}

\subsection{Evaluation Metrics}
Mean Average Precision (mAP) is widely used in MLIC, which mainly measures consistency between predicted ranking scores and ground-truth labels. However, MLTR~\cite{mltr} is formulated as an end-to-end generative framework that directly outputs final prediction sequences, rather than independently predicting probabilities for each category as in conventional two-stage methods. Therefore, mAP cannot be directly computed in this setting.

Following MLTR~\cite{mltr}, we adopt a group of set-based evaluation metrics to assess performance of end-to-end generative models. Given a predicted label set $\mathcal{P}$ and a ground-truth label set $\mathcal{G}$ for an image, Mean Intersection over Union (MIoU) is defined as
\begin{equation}
	\mathrm{MIoU}= \frac{1}{|\mathcal{D}|} \sum_{i=1}^{|\mathcal{D}|}
	\frac{|\mathcal{P}_i \cap \mathcal{G}_i|}
	{|\mathcal{P}_i \cup \mathcal{G}_i|},
	\label{eq:iou}
\end{equation}
where $\mathcal{D}$ denotes test dataset.

Similarly, set-level Mean Precision (MP) and Mean Recall (MR) are defined as
\begin{equation}
	\mathrm{MP}= \frac{1}{|\mathcal{D}|} \sum_{i=1}^{|\mathcal{D}|}
	\frac{|\mathcal{P}_i \cap \mathcal{G}_i|}
	{|\mathcal{P}_i|},
	\quad
	\mathrm{MR}= \frac{1}{|\mathcal{D}|} \sum_{i=1}^{|\mathcal{D}|}
	\frac{|\mathcal{P}_i \cap \mathcal{G}_i|}
	{|\mathcal{G}_i|}.
	\label{eq:p}
\end{equation}

Under this evaluation protocol, only three metrics are required to comprehensively evaluate performance of generative multi-label classification models, instead of relying on numerous evaluation criteria~\cite{evaluation_metrics}. In addition, for fair comparison with existing methods, we also report category-level metrics in experiments, except for mAP.

\subsection{Implementation Details}
To fairly evaluate the effectiveness of MoE, we minimize the impact of architectural variations. We adopt the encoder--decoder generative framework from MLTR~\cite{mltr}, while removing all CNN components and using only Transformer-based architectures ~\cite{transformer}. The encoder is a pretrained Swin Transformer, and the decoder is a standard Transformer decoder without modification, except that its FFN layers are replaced with the proposed FR-MoE modules.

The hidden dimension is set to $1024$, and the intermediate dimension of expert networks is $2048$. The model is implemented in PyTorch ~\cite{pytorch} and optimized using AdamW ~\cite{adamw}. The initial learning rate is set to $1\times10^{-5}$ for VOC, NUS-WIDE, and VG500, and $5\times10^{-5}$ for COCO. The batch size is set to $20$ for VOC, COCO, and NUS-WIDE, and $50$ for VG500, with a global batch size of $64$. All experiments are conducted on a single NVIDIA RTX 4090 GPU (24GB memory). We adopt a linear learning rate schedule with warmup, where the learning rate increases linearly during the first $20\%$ of epochs and then decays linearly to zero.

\subsection{Hyperparameter Analysis of FR-MoE}

We analyze the impact of model depth and width under the FR-MoE framework. Here, depth refers to the number of Transformer layers in the decoder, while width corresponds to the number of experts per layer. Although only a subset of experts is activated during inference, fixed routing enables selective expert utilization during training, effectively increasing model capacity under controlled computational cost.

\subsubsection{Experimental Setup}
We conduct systematic experiments across datasets by varying depth and width. The decoder depth is set between 4 and 6 layers to ensure comparability. We further vary the number of experts to study the effect of width. As model size increases with depth and expert count, GPU memory consumption also grows. For configurations exceeding memory limits, we reduce batch size by half to ensure feasibility.

\subsubsection{Results and Analysis}
\begin{figure*}[t]
	\centering
	
	\subfloat[VOC]{%
		\includegraphics[width=0.48\textwidth]{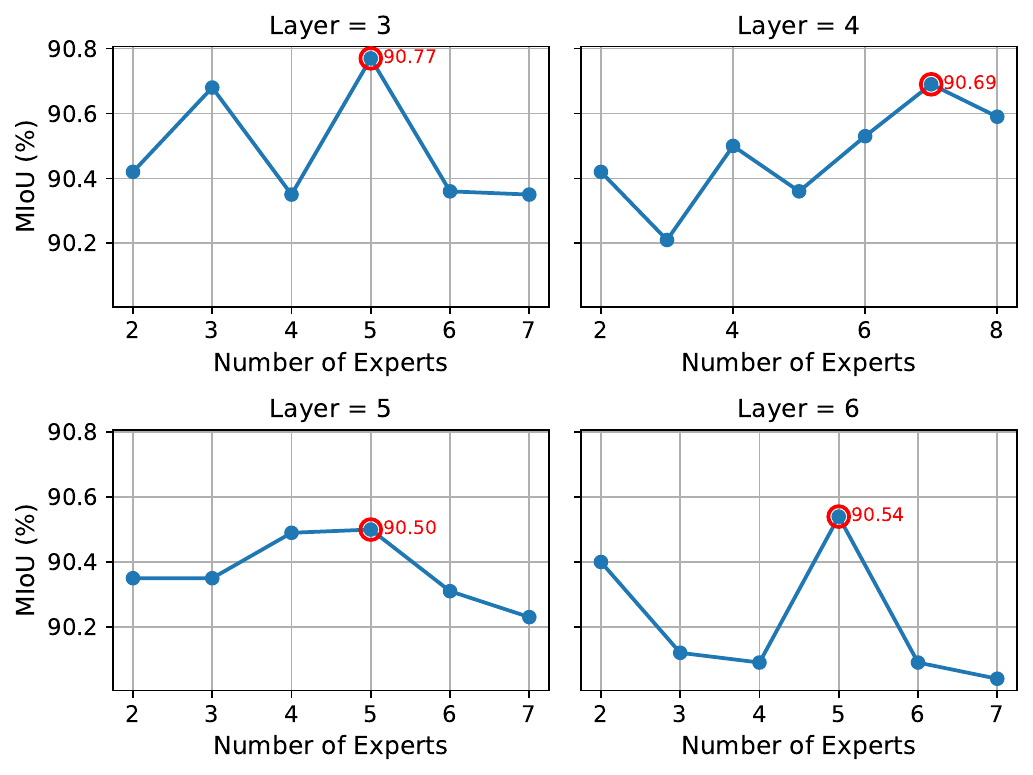}
		\label{fig:VOC}
	}
	\hfill
	\subfloat[COCO]{%
		\includegraphics[width=0.48\textwidth]{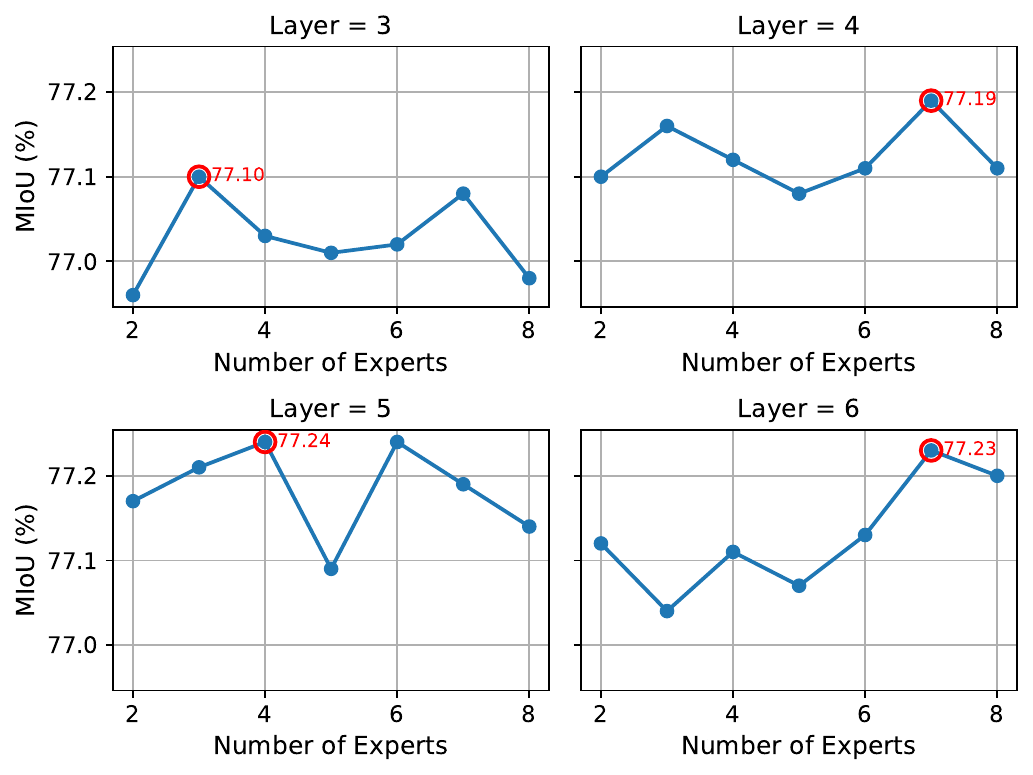}
		\label{fig:COCO}
	}
	
	\vspace{0.3cm}
	
	\subfloat[NUS-WIDE]{%
		\includegraphics[width=0.48\textwidth]{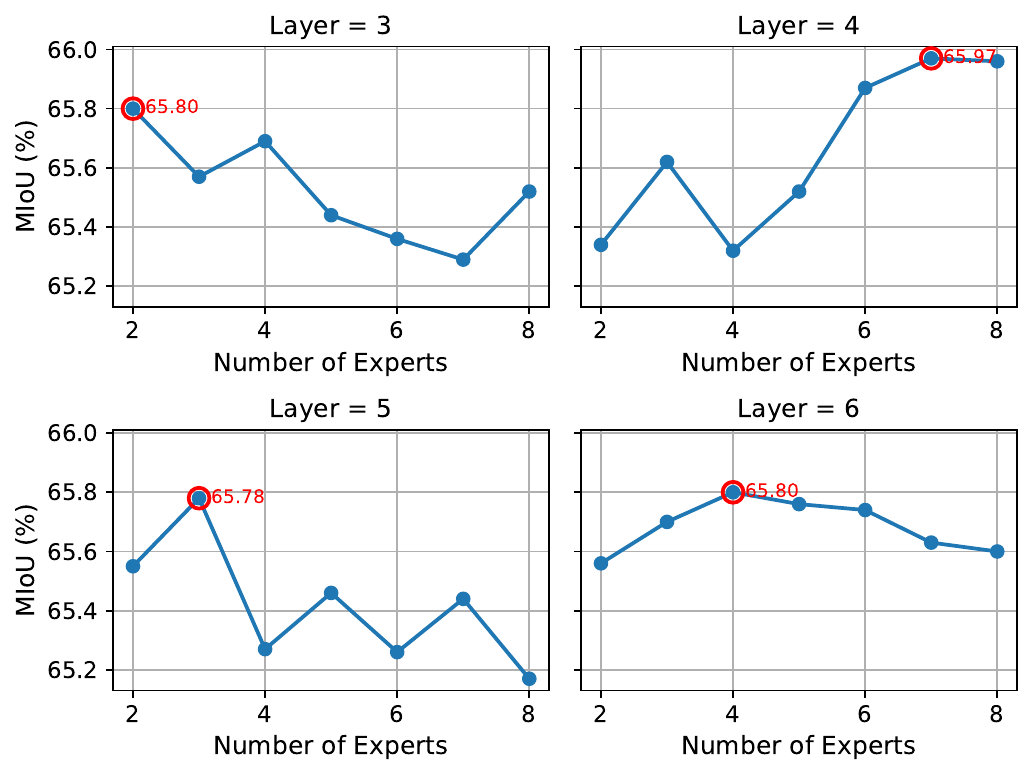}
		\label{fig:NUS}
	}
	\hfill
	\subfloat[VG500]{%
		\includegraphics[width=0.48\textwidth]{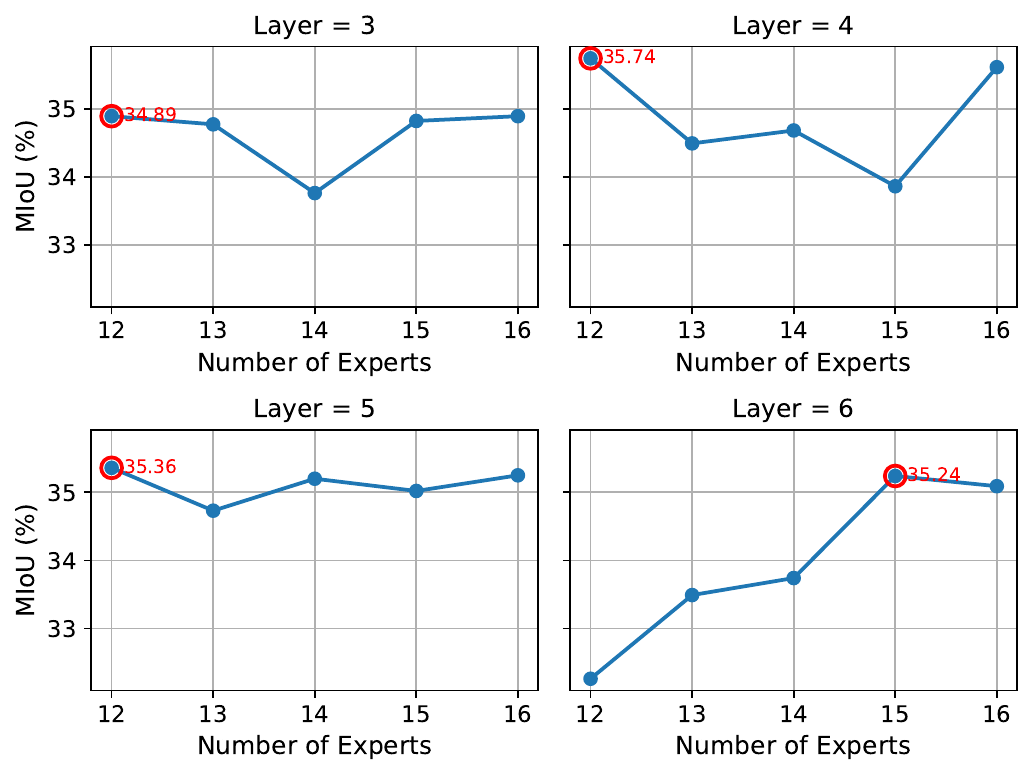}
		\label{fig:VG500}
	}
	
	\caption{MIoU under different layer depths and expert numbers, where the best configuration is highlighted with a red circle.}
	\label{fig:layer_expert_miou}
\end{figure*}

As shown in Fig.~\ref{fig:layer_expert_miou}, larger datasets generally benefit from more experts, indicating that increased capacity helps model complex label distributions. The optimal depth is typically around 4 layers, beyond which performance gains diminish or even degrade due to optimization difficulty.

Increasing the number of experts initially improves performance, as different experts capture distinct subspace representations, alleviating representation conflicts in shared parameters. However, excessive experts lead to performance degradation. This is likely because overly fine-grained expert partitioning approximates a degenerate case where each expert models a single label, weakening inter-label dependency modeling. Since MLIC relies on label co-occurrence and semantic dependencies, excessive decomposition harms global modeling ability.

Overall, FR-MoE requires a balance between depth and width. Moderate expert expansion improves capacity, while excessive scaling weakens dependency modeling. A moderate depth (around 4 layers) provides a good trade-off between expressiveness and optimization stability.

\subsection{Comparison with State-of-the-Art Methods}

\begin{table*}[!ht]
	\centering
	\caption{Comparative results on the VOC dataset, where the most important evaluation metric is MIoU (\%), and the best results are marked in \textbf{bold}.}
	\resizebox{1\textwidth}{!}{
		\begin{tabular}{llccccc}
			\toprule
			Method                             & Image encoder &                Loss                 &     Label  correlation     &       MP       &       MR       & \textbf{MIoU}  \\ \midrule
			ViT~\cite{vit}                 & -             &                 BCE                 & \multirow{3}{*}{\ding{55}} &     89.78      &     88.60      &     84.36      \\
			SwinT~\cite{swin_transformer}  & -             &                 BCE                 &                            &     93.04      &     92.15      &     88.44      \\
			IDA~\cite{ida}                 & SwinT         &                 BCE                 &                            &     93.96      &     91.88      &     88.84      \\ \midrule
			Query2Label~\cite{query2label} & SwinT         &                 BCE                 &  \multirow{7}{*}{global}   &     90.39      &     90.39      &     85.37      \\
			Query2Label~\cite{query2label} & Cvt           &                 BCE                 &                            &     88.33      &     88.83      &     82.81      \\
			Query2Label~\cite{query2label} & SwinT         &    ASY($\gamma+=0$, $\gamma-=1$)    &                            &     41.10      &     27.57      &     27.56      \\
			Query2Label~\cite{query2label} & Cvt           &    ASY($\gamma+=0$, $\gamma-=1$)    &                            &     22.58      &     28.52      &     17.27      \\
			ML-Decoder~\cite{ml-decoder}   & SwinT         &    ASY($\gamma+=0$, $\gamma-=4$)    &                            &     86.65      &     90.96      &     82.57      \\
			ML-Decoder~\cite{ml-decoder}   & TResNet       &    ASY($\gamma+=0$, $\gamma-=4$)    &                            &     91.61      &     92.68      &     87.53      \\
			GKGNet~\cite{gkgnet}           & Pyramid ViG-S & BCE+ASY($\gamma+=0$,   $\gamma-=2$) &                            &     86.77      &     89.87      &     82.36      \\ \midrule
			\textbf{FR-MoE (Ours)}             & SwinT         &                 CE                  &           local            & \textbf{95.65} & \textbf{93.19} & \textbf{90.77} \\ \bottomrule
		\end{tabular}
	}
	\label{tab:chap_5:voc}
\end{table*}

\begin{table*}[!ht]
	\centering
	\caption{Comparative results on the COCO dataset, where the most important evaluation metric is MIoU (\%), and the best results are marked in \textbf{bold}.}
	\resizebox{\textwidth}{!}{
		\begin{tabular}{llccccc}
			\toprule
			Method                             & Image encoder &               Loss                &     Label correlation      &       MP       &        MR         & \textbf{MIoU}  \\ \midrule
			ViT~\cite{vit}                 & -             &                BCE                & \multirow{3}{*}{\ding{55}} &     85.53      &       75.65       &     69.62      \\
			SwinT~\cite{swin_transformer}  & -             &                BCE                &                            &     88.58      &       80.91       &     75.01      \\
			IDA~\cite{ida}                 & SwinT         &                BCE                &                            &     89.23      &       79.93       &     74.53      \\ \midrule
			Query2Label~\cite{query2label} & SwinT         &                BCE                &  \multirow{7}{*}{global}   &     87.30      &       82.15       &     74.83      \\
			Query2Label~\cite{query2label} & Cvt           &                BCE                &                            &     81.47      &       71.01       &     64.24      \\
			Query2Label~\cite{query2label} & SwinT         &   ASY($\gamma+=0$, $\gamma-=1$)   &                            &     83.14      &       80.56       &     71.15      \\
			Query2Label~\cite{query2label} & Cvt           &   ASY($\gamma+=0$, $\gamma-=1$)   &                            &     53.41      &       18.67       &     18.67      \\
			ML-Decoder~\cite{ml-decoder}   & SwinT         &   ASY($\gamma+=0$, $\gamma-=4$)   &                            &     70.58      &  \textbf{88.60}   &     65.69      \\
			ML-Decoder~\cite{ml-decoder}   & TResNet       &   ASY($\gamma+=0$, $\gamma-=4$)   &                            &     86.23      &       79.64       &     72.68      \\
			GKGNet~\cite{gkgnet}           & Pyramid ViG-S & BCE+ASY($\gamma+=0$, $\gamma-=2$) &                            &     79.57      &       79.82       &     68.07      \\ \midrule
			\textbf{FR-MoE (Ours)}             & SwinT         &                CE                 &           local            & \textbf{89.71} & \underline{82.85} & \textbf{77.24} \\ \bottomrule
		\end{tabular}
	}
	\label{tab:chap_5:coco}
\end{table*}

\begin{table*}[!ht]
	\centering
	\caption{Comparative results on the NUS-WIDE dataset, where the most important evaluation metric is MIoU (\%), and the best results are marked in \textbf{bold}.}
	\resizebox{\textwidth}{!}{
		\begin{tabular}{llccccc}
			\toprule
			Method                             & Image encoder &               Loss                &     Label correlation      &       MP       &       MR       & \textbf{MIoU}  \\ \midrule
			ViT~\cite{vit}                 & -             &                BCE                & \multirow{3}{*}{\ding{55}} &     74.46      &     71.33      &     62.02      \\
			SwinT~\cite{swin_transformer}  & -             &                BCE                &                            &     75.61      &     75.38      &     64.79      \\
			IDA~\cite{ida}                 & SwinT         &                BCE                &                            &     75.20      &     73.90      &     63.78      \\ \midrule
			Query2Label~\cite{query2label} & SwinT         &                BCE                &  \multirow{7}{*}{global}   &     75.47      &     74.26      &     64.02      \\
			Query2Label~\cite{query2label} & Cvt           &                BCE                &                            &     69.50      &     66.69      &     57.25      \\
			Query2Label~\cite{query2label} & SwinT         &   ASY($\gamma+=0$, $\gamma-=1$)   &                            &     66.03      &     63.57      &     52.29      \\
			Query2Label~\cite{query2label} & Cvt           &   ASY($\gamma+=0$, $\gamma-=1$)   &                            &     67.05      &     70.06      &     56.67      \\
			ML-Decoder~\cite{ml-decoder}   & SwinT         &   ASY($\gamma+=0$, $\gamma-=4$)   &                            &     66.03      &     63.57      &     52.29      \\
			ML-Decoder~\cite{ml-decoder}   & TResNet       &   ASY($\gamma+=0$, $\gamma-=4$)   &                            &     62.99      & \textbf{87.67} &     59.44      \\
			GKGNet~\cite{gkgnet}           & Pyramid ViG-S & BCE+ASY($\gamma+=0$, $\gamma-=2$) &                            &     70.89      &     79.04      &     63.13      \\ \midrule
			\textbf{FR-MoE \ (Ours)}           & SwinT         &                CE                 &           local            & \textbf{78.27} &     75.16      & \textbf{65.97} \\ \bottomrule
		\end{tabular}
	}
	\label{tab:chap_5:nus}
\end{table*}

\begin{table*}[!ht]
	\centering
	\caption{Comparative results on the VG500 dataset, where the most important evaluation metric is MIoU (\%), and the best results are marked in \textbf{bold}.}
	\resizebox{\textwidth}{!}{
		\begin{tabular}{llcccccc}
			\toprule
			Method                             & Image encoder &               Loss                &     Label correlation      &        MP         &       MR       & \textbf{MIoU}  &  \\ \midrule
			ViT~\cite{vit}                 & -             &                BCE                & \multirow{3}{*}{\ding{55}} &       55.03       &     38.58      &     28.62      &  \\
			SwinT~\cite{swin_transformer}  & -             &                BCE                &                            &       57.68       &     42.51      &     31.54      &  \\
			IDA~\cite{ida}                 & SwinT         &                BCE                &                            &  \textbf{66.80}   &     32.26      &     27.18      &  \\ \midrule
			Query2Label~\cite{query2label} & SwinT         &                BCE                &  \multirow{7}{*}{global}   &       62.45       &     41.56      &     32.41      &  \\
			Query2Label~\cite{query2label} & Cvt           &                BCE                &                            &       62.13       &     28.27      &     23.50      &  \\
			Query2Label~\cite{query2label} & SwinT         &   ASY($\gamma+=0$, $\gamma-=1$)   &                            &       53.48       &     42.62      &     30.11      &  \\
			Query2Label~\cite{query2label} & Cvt           &   ASY($\gamma+=0$, $\gamma-=1$)   &                            &       45.02       &     37.24      &     25.11      &  \\
			ML-Decoder~\cite{ml-decoder}   & SwinT         &   ASY($\gamma+=0$, $\gamma-=4$)   &                            &       36.59       & \textbf{63.57} &     29.82      &  \\
			ML-Decoder~\cite{ml-decoder}   & TResNet       &   ASY($\gamma+=0$, $\gamma-=4$)   &                            & \underline{64.84} &     36.16      &     29.35      &  \\
			GKGNet~\cite{gkgnet}           & Pyramid ViG-S & BCE+ASY($\gamma+=0$, $\gamma-=2$) &                            &       51.66       &     49.74      &     33.07      &  \\ \midrule
			\textbf{FR-MoE \ (Ours)}           & SwinT         &                CE                 &                            &       54.43       &     54.17      & \textbf{35.74} &  \\ \bottomrule
		\end{tabular}
	}
	\label{tab:chap_5:vg}
\end{table*}

We conduct comprehensive comparisons on VOC, COCO, NUS-WIDE, and VG500 using MP, MR, and MIoU. Among these, MIoU serves as the primary metric due to its ability to measure overlap between predicted and ground-truth label sets.

\subsection{Overall Performance}
FR-MoE achieves the best MIoU across all datasets and maintains competitive MP and MR, demonstrating a strong balance between precision and recall.

On VOC (Table~\ref{tab:chap_5:voc}), FR-MoE achieves 90.77\% MIoU, outperforming SwinT~\cite{swin_transformer} (88.44\%) by 2.33 points and Query2Label~\cite{query2label} (85.37\%) by 5.40 points.  
On COCO (Table~\ref{tab:chap_5:coco}), FR-MoE achieves 77.24\% MIoU, surpassing SwinT by 2.23 points. While some methods (e.g., ML-Decoder) achieve high recall, their lower MIoU indicates redundant predictions. FR-MoE achieves a better precision--recall balance.  
On NUS-WIDE (Table~\ref{tab:chap_5:nus}), FR-MoE achieves 65.97\% MIoU, outperforming both SwinT and Query2Label.  
On VG500 (Table~\ref{tab:chap_5:vg}), FR-MoE achieves 35.74\% MIoU, outperforming GKGNet~\cite{gkgnet} (33.07\%) by 2.67 points. The advantage becomes more significant as label scale increases.

\subsection{Label Correlation Modeling}
Baseline methods without explicit label modeling (e.g., ViT~\cite{vit}, SwinT) show limited performance. Global modeling approaches (e.g., Query2Label, ML-Decoder~\cite{ml-decoder}) achieve moderate gains but lack stability in large-scale settings.

In contrast, FR-MoE performs local label correlation modeling within each image, avoiding interference from irrelevant global relationships. This leads to consistently better performance across datasets.

\subsection{Scalability and Stability}
From small-scale (VOC) to large-scale (VG500), FR-MoE consistently outperforms baselines, with larger gains on larger label spaces. This demonstrates strong scalability.

On VG500, where most methods achieve 28\%--33\% MIoU, FR-MoE reaches 35.74\%, indicating that the expert-based local modeling effectively mitigates label interference.

\subsection{Ablation Studies} \label{sec5:ablition}

\subsubsection{Shared Experts}

We evaluate the effect of shared experts on all four datasets. As shown in Table~\ref{tab:expert_share}, introducing shared experts consistently improves MIoU.

Specifically, MIoU improves by 0.59\% on VOC, 1.71\% on COCO, 1.23\% on NUS-WIDE, and 0.25\% on VG500. While MP and MR may fluctuate slightly, the overall trend shows improved overlap quality.

Shared experts enhance global semantic modeling and mitigate imbalanced expert utilization. They provide a stable representation path and improve robustness, especially in large-scale datasets such as COCO and NUS-WIDE. On VG500, improvements mainly appear in recall, indicating enhanced coverage rather than precision.

\begin{table}[!ht]
	\centering
	\caption{Performance comparison with and without shared expert (\%).}
	\begin{tabular}{ccccc}
		\toprule
		Model         &          Dataset          &  MP   &  MR   & MIoU    \\ \midrule
		Shared expert &   \multirow{2}{*}{VOC}    & 95.65 & 93.19 & 90.77   \\
		\ding{55}     &                           & 95.08 & 93.11 & 90.18   \\
		Shared expert &   \multirow{2}{*}{COCO}   & 89.71 & 82.85 & 77.24   \\
		\ding{55}     &                           & 88.42 & 81.87 & 75.53   \\
		Shared expert & \multirow{2}{*}{NUS-WIDE} & 78.27 & 75.16 & 65.97   \\
		\ding{55}     &                           & 75.43 & 76.76 & 64.74   \\
		Shared expert &  \multirow{2}{*}{VG500}   & 54.43 & 54.17 & 35.74   \\
		\ding{55}     &                           & 57.54 & 50.70 & 35.49   \\ \bottomrule
	\end{tabular}
	\label{tab:expert_share}
\end{table}

\subsubsection{Expert Fusion Strategy}

We compare fixed fusion (Direct) and learnable fusion (Learn). As shown in Table~\ref{tab:expert_merge}, the learnable strategy achieves the best MIoU across all datasets, with notable improvement on COCO.

The Direct strategy assumes equal importance of experts, which is suboptimal for varying input complexity. The Learn strategy adaptively adjusts expert contributions, leading to better performance and balanced metrics.

\begin{table}[!ht]
	\centering
	\caption{Performance comparison of different expert merge strategies on various datasets (\%).}
	\begin{tabular}{ccccc}
		\toprule
		Merge  &          Dataset          &  MP   &  MR   &      MIoU      \\ \midrule
		Learn  &   \multirow{2}{*}{VOC}    & 95.65 & 93.19 & \textbf{90.77} \\
		Direct &                           & 95.29 & 93.59 &     90.68      \\ \midrule
		Learn  &   \multirow{2}{*}{COCO}   & 89.71 & 82.85 & \textbf{77.24} \\
		Direct &                           & 88.52 & 82.96 &     76.32      \\ \midrule
		Learn  & \multirow{2}{*}{NUS-WIDE} & 78.27 & 75.16 & \textbf{65.97} \\
		Direct &                           & 77.51 & 75.81 &     65.87      \\ \midrule
		Learn  &  \multirow{2}{*}{VG500}   & 54.43 & 54.17 & \textbf{35.74} \\
		Direct &                           & 55.21 & 53.41 &     35.72      \\ \bottomrule
	\end{tabular}
	\label{tab:expert_merge}
\end{table}

\subsubsection{Label Co-occurrence Modeling}

We compare positive and negative correlation-based clustering. As shown in Table~\ref{tab:positive_negative}, positive correlation consistently yields better MIoU.

Positive correlation groups semantically related labels, enhancing joint modeling, while negative correlation separates mutually exclusive labels, weakening co-occurrence modeling. Since MLIC relies on modeling real co-occurring labels, positive correlation is more effective.

Under fixed routing, expert representations converge to their assigned label subsets. Positive clustering leads to coherent semantic clusters, while negative clustering results in fragmented representations. This explains the consistent superiority of positive correlation across datasets.

Overall, these results validate the effectiveness of the proposed fixed-routing spectral clustering strategy and highlight the importance of positive label co-occurrence in expert assignment.

\begin{table}[!ht]
	\centering
	\caption{Performance comparison between positive and negative settings on different datasets (\%).}
	\begin{tabular}{ccccc}
		\toprule
		Correlation & Dataset                   & MP    & MR    & MIoU  \\ \midrule
		Positive    & \multirow{2}{*}{VOC}      & 95.65 & 93.19 & 90.77 \\
		Negative    &                           & 96.21 & 92.38 & 90.44 \\ \midrule
		Positive    & \multirow{2}{*}{COCO}     & 89.71 & 82.85 & 77.24 \\
		Negative    &                           & 89.73 & 82.80 & 77.20 \\ \midrule
		Positive    & \multirow{2}{*}{NUS-WIDE} & 78.27 & 75.16 & 65.97 \\
		Negative    &                           & 77.51 & 75.81 & 65.87 \\ \midrule
		Positive    & \multirow{2}{*}{VG500}    & 54.43 & 54.17 & 35.74 \\
		Negative    &                           & 54.16 & 54.04 & 35.45 \\ \bottomrule
	\end{tabular}
	\label{tab:positive_negative}
\end{table}

\section{Conclusion} \label{sec5:conclution}

We propose a Fixed-Routing Mixture-of-Experts (FR-MoE) based generative MLIC method from the perspectives of label co-occurrence and model parameterization. The proposed method leverages label co-occurrence information to assign semantically related labels to the same expert prior to training, thereby explicitly modeling label dependencies through expert specialization. Unlike conventional MoE approaches that rely on dynamic routing mechanisms, FR-MoE adopts a fixed expert assignment strategy, which simplifies the training process while preserving model expressiveness and improving optimization stability. In addition, we analyze the impact of model depth and expert capacity on multi-label classification performance. Experimental results show that increasing the number of experts effectively improves performance on datasets with large label spaces. Extensive experiments on four benchmark datasets, including VOC, COCO, NUS-WIDE, and VG500, demonstrate the effectiveness of the proposed method. FR-MoE achieves the best performance across all datasets, highlighting its superiority and potential in MLIC tasks. Since FR-MoE is task-agnostic, future work will explore extending the proposed framework to MoE-based large language models to further validate its generality.

% \section*{Acknowledgments}
% This was was supported in part by......

%Bibliography
\bibliographystyle{unsrt}  
\bibliography{references}

\end{document}